\documentclass[11pt, a4paper, logo, copyright, nonumbering]{xiaomi}

\usepackage[numbers, sort&compress, square]{natbib}
\usepackage{dblfloatfix}
\usepackage[normalem]{ulem}
\usepackage{caption}
\usepackage{dramatist}
\usepackage{xspace}
\usepackage{pifont} 
\usepackage{multirow}
\usepackage{tcolorbox}
\usepackage{xltabular}
\usepackage{longtable}
\usepackage{hyperref}
\usepackage{wrapfig}

\usepackage{amsfonts}
\usepackage{amsmath}
\usepackage{amssymb}
\usepackage{lineno}
\usepackage{multirow}
\usepackage{adjustbox}

\usepackage[bottom]{footmisc}

\usepackage{CJKutf8}
\usepackage{setspace}
\usepackage{makecell}
\usepackage{graphicx}
\usepackage{subcaption}
\usepackage{multicol} 

\usepackage[utf8]{inputenc} 
\usepackage[T1]{fontenc}    
\usepackage{hyperref}
\usepackage{cleveref}
\usepackage{url}            
\usepackage{booktabs}       
\usepackage{amsfonts}       
\usepackage{nicefrac}       
\usepackage{microtype}      
\usepackage{xcolor}         
\usepackage{colortbl}
\usepackage{tcolorbox}
\usepackage{xspace}
\definecolor{BrickRed}{rgb}{.72,0,0}
\definecolor{darkgreen}{rgb}{0.0, 0.5, 0.0}
\definecolor{ForestGreen}{RGB}{34,139,34}
\definecolor{LakeBlue}{RGB}{0,61,153}
\definecolor{MiOrange}{RGB}{255,225,204}
\definecolor{Hex}{RGB}{225,213,231}

\hypersetup{
    colorlinks=true,
    allcolors=LakeBlue
}

\title{\centering LaPTone: Think in Latent, Paint in Pixels for Decoupled Tone Transfer}

\author{
  Xue Wu,
  Xinlin Xie,
  Wei Deng,
  Daiguo Zhou
}
\institute{
MiLM Plus, Xiaomi Inc.
}

\begin{document}

\begin{abstract}
Photorealistic tone transfer aims to transfer the tonal and color characteristics of a reference image to a content image while preserving its structure and texture. 
Existing methods struggle to balance semantic-aware color grading, inference efficiency, and content fidelity. We observe that tone transfer admits a decomposition into a resolution-independent semantic decision stage, which determines where and how to adjust colors, and a semantic-agnostic pixel mapping stage, which performs precise per-pixel coloring.
Building on this insight, we propose LaPTone, a decoupled framework following the principle ``Think in Latent, Paint in Pixels''. In a low-resolution latent space, a semantic tone-distribution modeling module predicts tone residuals in one step using a generative semantic prior and assigns region-aware grading strategies. A tone decoder maps these residuals to parameters to enable high-fidelity pixel-domain tone transfer. 
Experiments demonstrate that LaPTone achieves an improved content–style balance over state-of-the-art methods while maintaining efficient inference.
  Project page: \url{https://xuewu25.github.io/LaPTone/}.
\end{abstract}

\maketitle

\section{Introduction}
\label{sec:intro}

Photorealistic tone transfer~\cite{reinhard2001color} adjusts the tonality, color temperature, and color style of a reference image and applies them to a content image. Unlike artistic style transfer~\cite{gatys2016style,johnson2016perceptual,liu2025samam,trinh2026scadapter}, this task pursues natural photo retouching~\cite{luan2017deep,kolkin2019strotss}, which requires both semantically adaptive color adjustment and faithful preservation of structure and texture. Achieving these goals requires two complementary capabilities. First, the method must recognize semantic regions such as sky, vegetation, and skin, and assign appropriate color adjustments to each of them. Second, it must preserve structure and texture at the pixel level, ensuring that the color transformation does not introduce structural distortions or artifacts.

\begin{figure*}
    \centering
    \includegraphics[width=\textwidth]{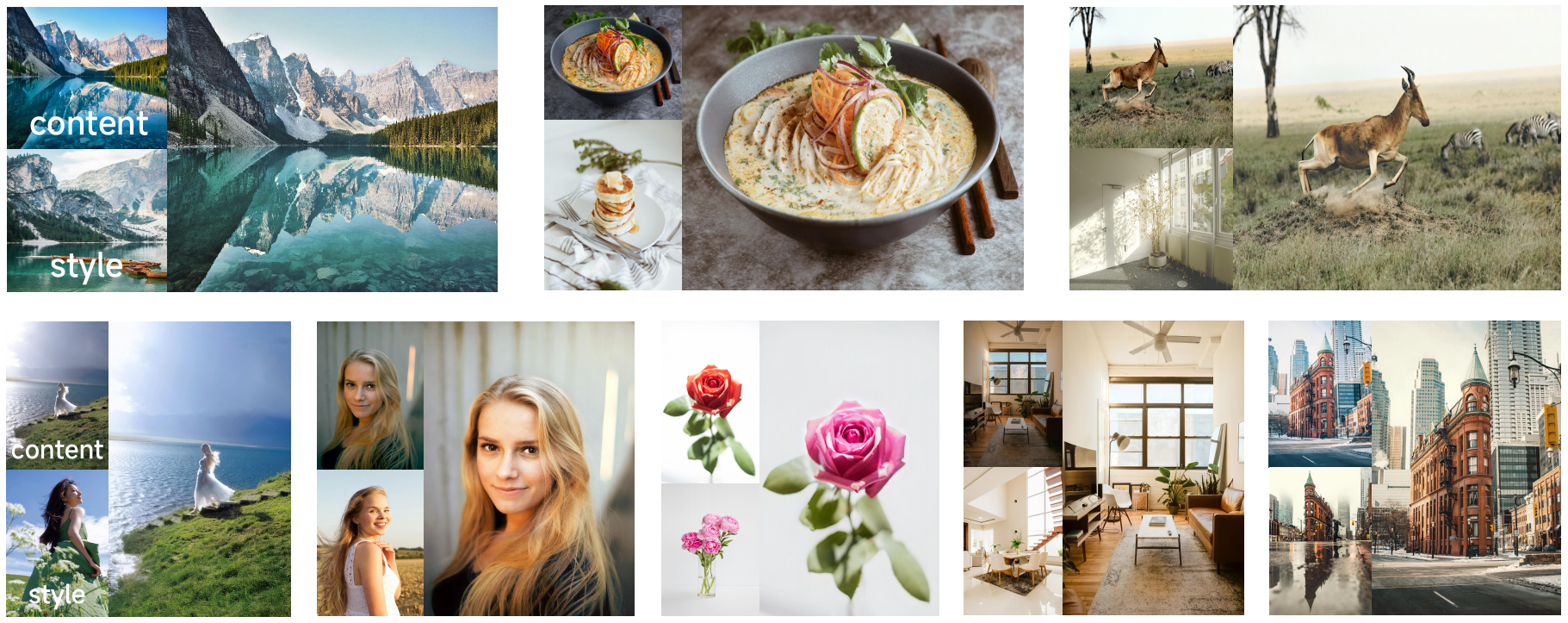}
    \caption{Showcases of our method performing tone style transfer across diverse scenarios.}
    \label{fig:showcase}
\end{figure*}


Existing methods each have shortcomings in the above two capabilities. 
Generative methods~\cite{rombach2022ldm,esser2024sd3} exploit large-scale pretrained priors and capture strong semantic-aware color grading such as a bluer sky or fairer skin tones from the reference image~\cite{sagecolor2025, deng2026ictone}.
However, their outputs arise from multi-step sampling initialized from random noise, where any bias is amplified into structural distortions that compromise content fidelity~\cite{meng2022sdedit,song2021sde}.
Moreover, the computational cost of iterative sampling grows steeply with resolution~\cite{rombach2022ldm}, which makes these methods impractical for real-time editing at high resolutions.
In contrast, parametric methods such as 3D lookup tables (3D LUT)~\cite{zeng2022LUT}, bilateral grids~\cite{gharbi2017deepbilateral,chen2007bilateral}, or transformation matrices~\cite{ke2023neuralpreset} model color adjustment as a low-dimensional color mapping. 
They support spatially varying mappings and preserve structure, but their color remapping lacks explicit semantic guidance and cannot produce semantically consistent adjustments across regions. 
In short, existing methods either provide semantic color-grading capability at the expense of fidelity and inference efficiency, or preserve fidelity and speed while lacking semantic awareness.

Our core insight is that tone transfer can be naturally decoupled into two subproblems: determining where and how colors should be adjusted, and applying these adjustments per pixel. The former relies on low-frequency color and semantic layout and is resolution-independent, while the latter works on full-resolution edges and textures without semantic reasoning. Owing to their distinct frequency priors, joint optimization creates competing demands among semantic alignment, inference efficiency, and content fidelity, consistent with prior designs that separate low- and high-frequency modeling~\cite{fu2019vectorization, sun2024CSD-MT}. 

Building on this insight, we propose LaPTone, a decoupled tone transfer framework. LaPTone decomposes tone transfer into a semantic grading decision stage and a pixel-level mapping stage.
The decision stage learns region-aware tone distributions in a low-resolution latent space conditioned on the content and reference images.
We exploit the task characteristic that content structure remains fixed while only tonal statistics are modified~\cite{pitie2007ndim, galor2026hist2style}. Initializing the flow trajectory from the content latent anchors outputs near the input manifold, which reduces prediction uncertainty and improves efficiency.
The mapping stage converts the learned tone prior into a bilateral-grid color transform. Guided by the full-resolution content image, it performs resolution-independent pixel-wise tone remapping, delivering high-fidelity, texture-preserving tone transfer at low-latency speed.
As shown in \autoref{fig:showcase}, LaPTone transfers tone style accurately across diverse scenarios. It adapts reference colors to semantic regions while preserving the texture details of the content image.

Our main contributions are summarized as follows:
\begin{enumerate}
\item We present a decoupled tone transfer framework that separates semantic grading decisions from pixel-level mapping. By separating these two responsibilities into a semantic grading decision stage and a pixel-level mapping stage, our framework simultaneously supports semantic-aware grading and structure preservation.

\item We propose a one-step residual tone prediction method. It predicts tone residuals in the latent space to yield region-aware grading decisions. Such residual prediction upon the content latent further reduces prediction uncertainty in generative paradigms.

\item We propose a tone decoder that decodes the tone residual distribution into local affine transform parameters. Guided by the full-resolution content image, these transforms support high-fidelity, low-latency tone transfer at arbitrary resolutions.
\end{enumerate}
\section{Related Works}
\label{sec:related_works}

\noindent\textbf{Statistical Matching and Feature Transformation.}
Early methods align global first- and second-order statistics, such as mean-variance matching \cite{reinhard2001color} and histogram transfer \cite{pitie2007ndim}. 
While efficient, they produce global color cast when content and reference differ semantically, though their distribution-matching formulation is still impactful. Later methods build on the whitening-coloring transform (WCT) in deep feature space. Original WCT \cite{li2017wct} targets artistic transfer and introduces structural artifacts for photorealistic stylization. PhotoWCT \cite{li2019photowct} adapts pooling masks, unpooling and a closed-form photorealistic smoothing step to enforce spatial consistency. WCT\(^2\) \cite{yoo2019wct2} performs the transform in the wavelet domain with frequency decomposition and skip connections to reduce color distortion. CAP-VSTNet \cite{wen2023capvstnet} leverages an invertible network, Cholesky-based coloring and Matting Laplacian loss to preserve content affinity and mitigate structural degradation.

\noindent\textbf{Parametric Transformation.}
Parametric methods model grading as a low-dimensional color mapping, such as lookup tables, bilateral grids, or transformation matrices, which enable efficient deployment. 
The 3D LUT is an industry-standard operator that maps colors nonlinearly in RGB space through a three-dimensional grid. SA-LUT~\cite{gong2025salut} introduces content-style cross attention and extends the 3D LUT to a 4D table conditioned on a context map. This enables spatially adaptive color mapping for pixels with identical RGB values but different contextual surroundings. PETAL~\cite{zhu2026petal} learns tone-sensitive, semantic-agnostic style embeddings that drive 5D neural LUT grading in the Lab and xy space. AceTone~\cite{ma2026acetone} couples LUT-parameter generation with a vision-language model (VLM) and compresses a 3D LUT into discrete tokens with a VQ-VAE~\cite{razavi2019vqvae}, supporting text- and reference-guided grading. Xia et al.~\cite{xia2020jbsn} learn per-pixel local grading mappings on bilateral grids. Joint bilateral upsampling lifts these mappings to full resolution, enabling spatial awareness and real-time inference on mobile devices. Neural-Preset~\cite{ke2023neuralpreset} constructs independent color presets based on neural transformation matrices and supports rapid style switching. 
StatLUT~\cite{wang2026statlut} uses Lab-domain color statistics and a lightweight diffuser for distortion-free, text-controllable photorealistic tone transfer via 3D LUTs. 
Hist2Style~\cite{galor2026hist2style} combines LUTs with bilateral grids and distills large-model style knowledge into a bilateral-grid LUT conditioned on a style histogram.

\noindent\textbf{Flow and Diffusion.} 
Recent works recast color transfer as continuous distribution transport and conditional generation. ColorFM-O~\cite{he2026colorfm} learns a velocity field conditioned on content and reference images. It builds an approximately linear distribution-transport path via semantic-region distribution matching and hierarchical color coupling, and completes color transfer with numerical integration. ColorFM-L~\cite{he2026colorfm} distills pseudo-pairs generated by ColorFM-O into a feed-forward model. It directly predicts parameters for bidirectional linearized transport from implicit state features to perform one-shot color transfer.
SAGE-Color~\cite{sagecolor2025} introduces a semantic appearance grounding mechanism within a flow-based editing framework. It treats the reference as color evidence rather than a spatial template and locates semantically compatible regions in the content image to transfer appearance while preserving structure. ICTone~\cite{deng2026ictone} concatenates content and reference images as input to a DiT~\cite{peebles2023dit} model. It establishes implicit cross-image semantic associations via masked inpainting and global self-attention, enabling reference-guided color transfer without explicit registration.

In summary, existing methods suffer from clear limitations. Statistical matching lacks regional semantic modeling, Parametric methods support spatially varying mappings but lack explicit semantic guidance to assign semantic-aware adjustments. Generative methods bring heavy inference cost and structural distortion. We propose LaPTone, a decoupled framework for semantic grading decisions and pixel-level mapping.

\begin{figure*}[t]
    \centering
    \includegraphics[width=\textwidth]{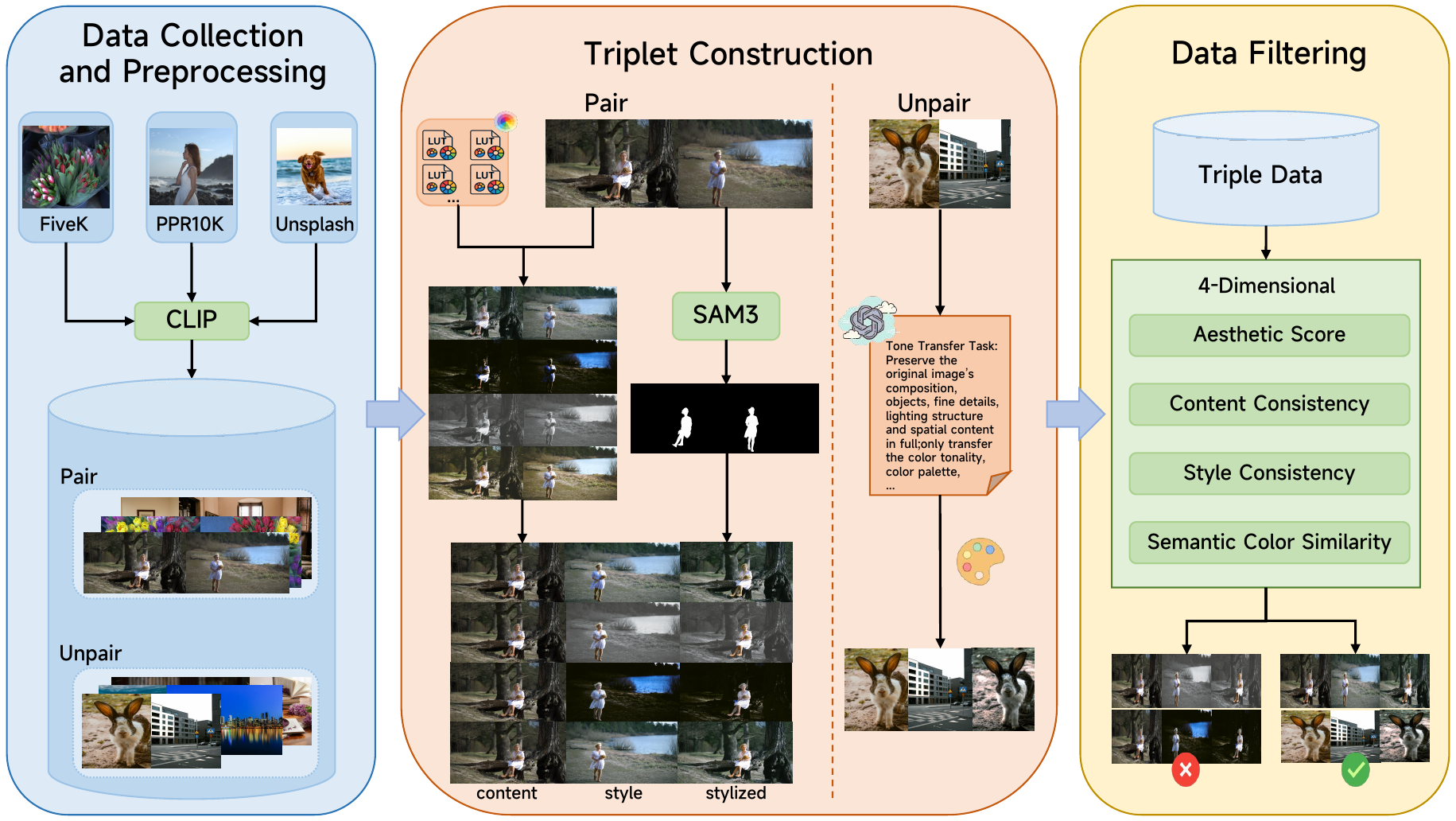}
    \caption{Overview of the dataset construction pipeline. (1) Data collection and preprocessing: raw images are collected from PPR10K, MIT-Adobe FiveK and Unsplash. CLIP features are extracted to split samples into paired and unpaired scenarios. (2) Triplet construction: 4K LUTs are applied to semantically consistent regions for paired samples; for unpaired samples, LLMs generate target tones to derive color mappings for synthesizing triplet targets. (3) Data filtering: triplets are filtered by aesthetic quality, content consistency, style consistency and semantic color similarity.}
    \label{fig:dataset_pipeline}
\end{figure*}

\section{Method}
\label{sec:method}

\subsection{Dataset Construction} Figure~\ref{fig:dataset_pipeline} illustrates our dataset construction pipeline, which comprises three stages: data collection and preprocessing, triplet construction, and data filtering.

\noindent\textbf{Data Collection and Preprocessing}.
We collect source images from PPR10K~\cite{liang2021ppr10k}, MIT--Adobe FiveK~\cite{bychkovsky2011learning}, and Unsplash~\cite{unsplashwebsite}. PPR10K offers retouched paired portraits, and MIT--Adobe FiveK contains 5,000 RAW images suitable for tone transfer. To enrich scene diversity, we collect Unsplash images spanning six categories: urban, portraits, landscapes, indoor, food, and animals. We extracts CLIP~\cite{radford2021clip} features for pairwise similarity calculation to split images into paired and unpaired candidate sets. We also gather and deduplicate 4,000 professional LUTs to build the LUT library.

\noindent\textbf{Triplet Construction.}
Triplets are built from paired candidates and the LUT library. For each input image, we first perform semantic segmentation~\cite{carion2025sam3} to obtain pixel-level semantic masks. We then assign the same LUT to regions within each semantic category for color mapping, yielding semantically consistent triplets $(x_{c}, x_{s}, x_{gt})$. For unpaired candidates, generative models produce reference-guided recolored outputs that preserve content structure while transferring tone. Since generative editing may introduce structural distortion, we estimate the color mapping between the original and generated image and reapply this mapping to the original input. This transfers the target tone style while eliminating undesired structural changes.

\noindent\textbf{Data Filtering.} Triplets from the above pipeline inevitably contain noise, such as structural distortion, style mismatch, or cross-semantic color conflicts. We therefore filter all candidate samples using four independent evaluation metrics. Content consistency constrains the main structure between the content and stylized images and removes samples with obvious deformation or artifacts. Style consistency measures the degree of style matching between the style reference image and the stylized result. Semantic color similarity leverages a VLM to evaluate the consistency between the style reference image and the stylized result. Aesthetic evaluation assesses the visual appeal of the stylized image. 
We construct 7M raw triplets. After filtering, we retain 500K qualified candidates and finally select 1.4K high-quality triplets for our model training.

\subsection{LaPTone}

Given a content image $x_{{c}}$ and a style reference image $x_{{s}}$, the goal is to transfer the tone distribution of $x_{{s}}$ to $x_{{c}}$ while preserving the content structure and texture details.

\begin{figure*}[t]
 \centering
 \includegraphics[width=0.98\textwidth]{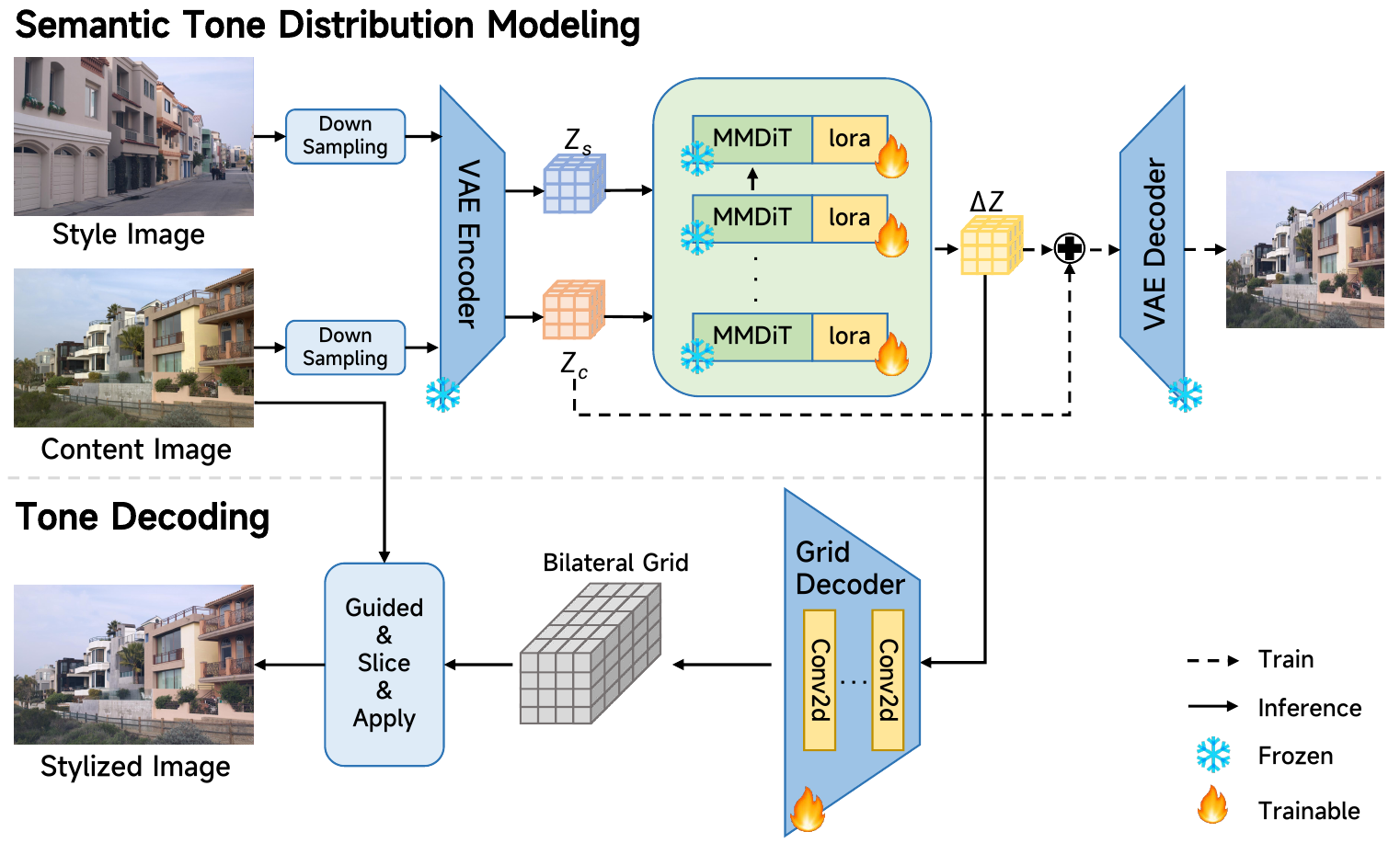}
 \caption{Overview of LaPTone. (a) Semantic tone-distribution modeling: a frozen VAE encodes content and style images. MMDiT predicts the tone residual in one step, taking the content latent as initialization and the style latent as condition. (b) Tone decoding: the residual is decoded into bilateral-grid parameters. Bilateral slicing applies resolution-independent local affine transforms guided by the full-resolution content image for high-fidelity tone adjustment.}
 \label{fig:framework}
\end{figure*}

Motivated by the distinct representational demands of semantic grading decisions and pixel-level mapping, we decouple tone transfer into two modules, as illustrated in Fig.~\ref{fig:framework}. The semantic tone-distribution modeling module works within the latent space and leverages a generative semantic prior to predict tone residuals in one step. The tone decoder then maps these residuals to bilateral-grid parameters and conducts pixel-domain coloring via resolution-independent local affine transforms. This decoupling enables each stage to focus on computations aligned with its own representation needs, effectively balancing color-grading quality and content fidelity.

\subsubsection{Semantic Tone Distribution Modeling}
\label{sec:stage1}
This module implements the semantic grading decision stage. It infers the target tone distribution of the content image given the style reference.
Color-grading decisions are high-level semantic judgments. They rely on coarse cues including scene layout, region semantics and global tone trends, and they ignore high-frequency textures. This allows low-resolution inference and reduces the generative computation cost. Accordingly, we first resize $x_c$ and $x_s$ to the same low resolution, obtaining $x_{c}^{low}$ and $x_s^{low}$, 
and then use a frozen VAE encoder to obtain the corresponding latent variables:
\begin{equation}
 z_{c} = \mathcal{E}(x_{{c}}^{low}), \qquad
 z_{s} = \mathcal{E}(x_{{s}}^{low}),
 \label{eq:encode}
\end{equation}
where $z_{c}, z_{s} \in \mathbb{R}^{(h/8) \times (w/8) \times 16}$, $h,w$ are the spatial dimensions of the low-resolution inputs, and the VAE encoder applies a 8× spatial downsampling.

Unlike diffusion or flow-matching~\cite{lipman2023flow} models that start from random noise and iterate, we take the content latent $z_{c}$ as the initial noise and the style latent $z_{s}$ as the sole reference condition. The model predicts a tone residual
$\Delta z$ in one step, which only encodes the tone-distribution shift from $z_{c}$ toward the reference.
\begin{equation}
 \Delta z = v_{\theta}(
 z_{c},\; z_{s};\, \theta ),
 \label{eq:mmdit}
\end{equation}
where $v_{\theta}$ is the MMDiT with trainable LoRA parameters $\theta$. Since both latents are observed, this is a deterministic mapping rather than a sampling process starting from random noise. This design brings two benefits: content structure is already preserved within $z_{c}$, so the residual purely represents tone transformation; the residual space is much simpler than the full image latent space, enabling deterministic one-step prediction. 

We build upon flow matching but fix the time step and collapse iterative integration into one-step prediction. During training, we freeze the pretrained MMDiT weights and optimize only the injected LoRA parameters for tone transfer. At inference, one-step prediction yields the tone residual, and the pretrained semantic prior empowers MMDiT to produce region-aware tone transfers. The standard flow-matching objective fits a velocity field along linear interpolation paths~\cite{liu2023rectflow}:
\begin{equation}
 \mathcal{L}_{{flow}}^{{std}}
 = \mathbb{E}_{z_{0},\, z_1,\, t}
 \Big[ \big\| v_t - v_{\theta}\big(z_{t},\, s,\, t\big) \big\|_2^{2} \Big],
 \label{eq:flow-std}
\end{equation}
where $z_{0}$ denotes the target latent, $z_1 \sim \mathcal{N}(0,\mathbf{I})$ is standard Gaussian noise, $z_{t} = (1-t)z_0 + t z_1$ is the latent interpolated at time $t$, $v_t = z_1 - z_0$ is the ground-truth velocity, $v_{\theta}(\cdot)$ is the learned velocity field conditioned on $s$, and $s$ represents the reference condition.

By fixing $t=1$, our objective simplifies to
\begin{equation}
 \mathcal{L}_{{flow}}
 = \mathbb{E}_{z_{gt},\, z_c}
 \Big[ \big\| (z_{gt} - z_c) - \Delta z \big\|_2^{2} \Big],
 \label{eq:flow}
\end{equation}
where $z_{gt} = \mathcal{E}(x_{{gt}}^{low})$. We add the predicted residual to $z_{c}$ and decode with the frozen VAE $\mathcal{D}$: $x_{{pred}} = \mathcal{D}\big(z_{c} + \Delta z\big)$. To boost structural and textural fidelity, we further incorporate an LPIPS perceptual loss~\cite{zhang2018lpips}:
\begin{equation}
 \mathcal{L}_{{LPIPS}}^{1} =
 \sum_{l} w_{l} \big\|
 \phi_{l}(x_{{pred}}) - \phi_{l}(x_{gt}^{low})
 \big\|_2^{2},
 \label{eq:lpips}
\end{equation}
where $\phi_{l}$ extracts features from layer $l$ of a pretrained perceptual network and $w_{l}$ is the corresponding weight. The total loss for this stage is
\begin{equation}
\mathcal{L}_{modeling} = \mathcal{L}_{{flow}} + \lambda_{LPIPS}^{1}\, \mathcal{L}_{{LPIPS}}^{1},
 \label{eq:stage1_loss}
\end{equation}
where $\lambda_{LPIPS}^{1}$ is the weight of the LPIPS loss.

\subsubsection{Tone Decoding}
\label{sec:stage2}
The tone decoder implements the pixel-level mapping stage, converting the tone residual into an edge-preserving color-mapped result at the original resolution. Direct upsampling of low-resolution graded outputs fails to recover high-frequency details, so we adapt a bilateral grid as our tone decoder. This structure arranges adjustment parameters over the joint spatial-luminance domain to avoid cross-edge interpolation and preserve fine details~\cite{chen2007bilateral,gharbi2017deepbilateral}. Unlike prior methods that regress grids from pixel-space signals, we decode the bilateral grid from the latent tone residual, decoupling semantic grading decisions from pixel-level mapping. This decoder replaces the VAE decoder to maintain structural fidelity.

Our trainable tone decoder $\mathcal{B}$ maps the tone residual $\Delta z$ to a bilateral grid $\mathcal{G}$:
\begin{equation}
\mathcal{G} = \mathcal{B}(\Delta z) \in \mathbb{R}^{H_{g} \times W_{g} \times S \times (3\times 4)} , \label{eq:grid}
\end{equation}
where $H_{g}$ and $W_{g}$ denote the grid spatial size, $S$ is the number of luminance bins, and each grid cell stores a set of $3\times 4$ affine transformation matrix.

Color mapping is performed via bilateral slicing to render a full-resolution output. For each pixel $p$ of the content image, we construct a query from its normalized coordinates $(x(p), y(p))$ and normalized luminance $I(p)$. 
Trilinear interpolation over the $2\times2\times2$ nearest grid vertices in the $(x,y,I)$ space yields the per-pixel affine coefficients $W(p)\in\mathbb{R}^{3\times 4}$, and the pixel is transformed as:
\begin{equation}
x_{{out}}(p) = W(p)\, [x_{{c}}(p); 1].
\label{eq:slice}
\end{equation}

Three losses jointly supervise this decoding stage:
\begin{equation}
\mathcal{L}_{decoding} = \mathcal{L}_{{mse}} + \lambda_{{smooth}}\, \mathcal{L}_{{smooth}} + \lambda_{{LPIPS}}^{2}\, \mathcal{L}_{{LPIPS}}^{2}. \label{eq:loss}
\end{equation}
$\mathcal{L}_{{mse}}$ is pixel-wise reconstruction MSE between $x_{{out}}$ and the ground truth $x_{{gt}}$:
\begin{equation}
\label{eq:mse}
\mathcal{L}_{{mse}} = \frac{1}{N}\sum_{p} \big\| x_{{out}}(p) - x_{{gt}}(p) \big\|_2^2.
\end{equation}
$\mathcal{L}_{{smooth}}$ regularizes neighboring grid cells along spatial and luminance dimensions to suppress abrupt coefficient jumps and block artifacts:

\begin{equation}
\label{eq:smooth}
\begin{split}
\mathcal{L}_{{smooth}} = \sum_{(i,j,k)} &\; \big|\mathcal{G}(i{+}1,j,k) - \mathcal{G}(i,j,k)\big| \\
&+ \big|\mathcal{G}(i,j{+}1,k) - \mathcal{G}(i,j,k)\big| \\
&+ \big|\mathcal{G}(i,j,k{+}1) - \mathcal{G}(i,j,k)\big|.
\end{split}
\end{equation}
$\mathcal{L}_{{LPIPS}}^{2}$ is the perceptual loss:

\begin{equation}
 \mathcal{L}_{{LPIPS}}^{2} =
 \sum_{l} w_{l} \big\|
 \phi_{l}(x_{{out}}) - \phi_{l}(x_{{gt}})
 \big\|_2^{2}.
 \label{eq:lpips_stage2}
\end{equation}

\section{Experiments}
\label{sec:experiments}

\subsection{Experiment Setup}

\noindent\textbf{Benchmarks.}
We evaluate on two photorealistic tone-transfer benchmarks.
\textbf{PST50}~\cite{gong2025salut} is a widely adopted high-quality evaluation set with carefully curated content-style pairs.
\textbf{TST2K}~\cite{deng2026ictone} covers diverse real-world scenes and tone styles, offering a more challenging test for generalization.

\noindent\textbf{Metrics.}
We evaluate from six complementary dimensions.
(1)~\textbf{Content consistency:} Content Sim.~\cite{ke2023neuralpreset} computes SSIM~\cite{wang2004ssim} over edge maps extracted by an LDC network~\cite{soria2022ldc}, measuring structural preservation while suppressing interference from tone variations.
(2)~\textbf{Style consistency:} Style Sim.~\cite{ke2023neuralpreset} quantifies feature-level alignment between the output and style reference.
(3)~\textbf{Color accuracy:} $\Delta$E uses the CIEDE2000 metric~\cite{sharma2005ciede2000} in CIELAB space to measure perceptual per-pixel color error.
(4)~\textbf{Aesthetic quality:} AesCLIP~\cite{sheng2023aesclip} is a CLIP-based aesthetic evaluator trained with contrastive learning, aligned with human aesthetic preferences.
(5)~\textbf{Content-style balance:} Dist2Ideal~\cite{wang2026statlut} calculates the Euclidean distance from a sample to the ideal point on the content-style similarity plane, jointly reflecting content consistency and style consistency.
(6)~\textbf{Inference efficiency:} Time (s) records the average per-image inference latency. 

\noindent\textbf{Baselines.}
We compare against 8 representative methods: (1)~\textbf{Statistical Matching and Feature Transformation:} CAP-VSTNet~\cite{wen2023capvstnet};
(2)~\textbf{Parametric Transformation:} SA-LUT~\cite{gong2025salut}, Neural-Preset~\cite{ke2023neuralpreset},
AceTone~\cite{ma2026acetone}, ColorFM-L~\cite{he2026colorfm}, and PETAL~\cite{zhu2026petal};
(3)~\textbf{Flow and Diffusion:}
SAGE-Color~\cite{sagecolor2025}, and ICTone~\cite{deng2026ictone}.
All baselines are faithfully reproduced following their original papers and official implementations.

\noindent\textbf{Implementation.}
We train our framework in two separate stages on eight NVIDIA H200 GPUs with distributed training.
For the modeling stage, we adopt Qwen-Image-Edit-2511~\cite{wu2025qwenimage} as the backbone and fine-tune it on our constructed triplet dataset with 1420 triplets via LoRA~\cite{hu2021lora}.
The content image and style image are resized to $h=w=512$.
We use the AdamW optimizer with a learning rate of $1\times10^{-4}$ and weight decay of $0.01$, and optimize this stage for 50{,}000 iterations.
The decoding stage implements a lightweight bilateral-grid decoder, which is trained independently under the same optimizer and learning rate configuration for 90{,}000 iterations.
We set $\lambda_{LPIPS}^1=0.1$, $\lambda_{smooth}=2\times10^{-5}$, and $\lambda_{LPIPS}^2=0.1$.

\subsection{Quantitative Comparison}

\begin{table*}[h]
\centering
\footnotesize
\setlength{\tabcolsep}{2pt} 
\caption{Results on PST50 and TST2K benchmarks. $\uparrow$: higher better; $\downarrow$: lower better. Best results are in bold and the second best are underlined. Avg.\ Rank: average rank across six metrics.}
\label{tab:quant_result}
\begin{tabular}{@{}lcccccccc@{}}
\toprule
Dataset & Method & Content Sim. $\uparrow$ & Style Sim. $\uparrow$ & Dist2Ideal $\downarrow$ & $\Delta$E $\downarrow$ & AesCLIP $\uparrow$ & Time(s) $\downarrow$ & Avg.\ Rank $\downarrow$ \\
\midrule
\multirow{9}{*}{PST50~\cite{gong2025salut}}
& CAP-VSTNet~\cite{wen2023capvstnet} & 0.7117 & 0.9062 & 0.3283 & 10.9045 & 2.7527 & 0.2806 & 5.50 \\
& SA-LUT~\cite{gong2025salut} & 0.7287 & 0.6499 & 0.4749 & 8.6237 & 2.9432 & 1.1059 & 6.33 \\
& Neural-Preset~\cite{ke2023neuralpreset} & 0.7730 & 0.7026 & 0.4131 & 10.9907 & 2.4449 & \textbf{0.0107} & 6.00 \\
& AceTone~\cite{ma2026acetone} & \textbf{0.8165} & 0.5451 & 0.5244 & \textbf{7.3956} & 2.2267 & 3.5601 & 6.00 \\
& PETAL~\cite{zhu2026petal} & 0.7691 & 0.8266 & 0.3204 & 8.1764 & 2.9904 & 0.5194 & 4.00 \\
& ColorFM-L~\cite{he2026colorfm} & 0.7844 & \underline{0.9093} & \underline{0.2524} & 9.9831 & \underline{3.3435} & \underline{0.1628} & \underline{2.83} \\
& SAGE-Color~\cite{sagecolor2025} & 0.7123 & 0.7906 & 0.3914 & 10.7843 & 2.6262 & 6.1278 & 7.17 \\
& ICTone~\cite{deng2026ictone} & 0.7390 & 0.8559 & 0.3247 & 7.8502 & 2.7244 & 4.1797 & 5.17 \\
& LaPTone & \underline{0.8125} & \textbf{0.9120} & \textbf{0.2243} & \underline{7.6858} & \textbf{3.5551} & 0.6798 & \textbf{2.00} \\
\midrule
\multirow{9}{*}{TST2K~\cite{deng2026ictone}}
& CAP-VSTNet~\cite{wen2023capvstnet} & 0.6699 & 0.8868 & 0.3625 & 9.9042 & 6.9224 & 0.1509 & 6.50 \\
& SA-LUT~\cite{gong2025salut} & 0.6883 & 0.5319 & 0.5905 & 10.0361 & 6.7107 & 0.6558 & 8.33 \\
& Neural-Preset~\cite{ke2023neuralpreset} & 0.8240 & 0.7610 & 0.3215 & 9.1700 & 7.6510 & \textbf{0.0105} & 5.33 \\
& AceTone~\cite{ma2026acetone} & \textbf{0.9117} & 0.6431 & 0.3795 & 8.6296 & 7.7678 & 3.1072 & 5.67 \\
& PETAL~\cite{zhu2026petal} & 0.7996 & 0.8188 & 0.2942 & 7.8766 & 7.7100 & 0.3322 & 4.33 \\
& ColorFM-L~\cite{he2026colorfm} & 0.8280 & \underline{0.9104} & \underline{0.2068} & 7.8992 & 7.8863 & \underline{0.0791} & \underline{2.67} \\
& SAGE-Color~\cite{sagecolor2025} & 0.7502 & 0.8413 & 0.3183 & 8.5913 & 7.6739 & 6.0327 & 6.00 \\
& ICTone~\cite{deng2026ictone} & 0.7261 & 0.8900 & 0.3108 & \underline{5.6771} & \underline{7.9707} & 5.8312 & 4.33 \\
& LaPTone & \underline{0.8297} & \textbf{0.9222} & \textbf{0.1993} & \textbf{5.5581} & \textbf{8.0652} & 0.5861 & \textbf{1.83} \\
\bottomrule
\end{tabular}
\end{table*}

\begin{figure*}[t]
 \centering
 \includegraphics[width=\textwidth]{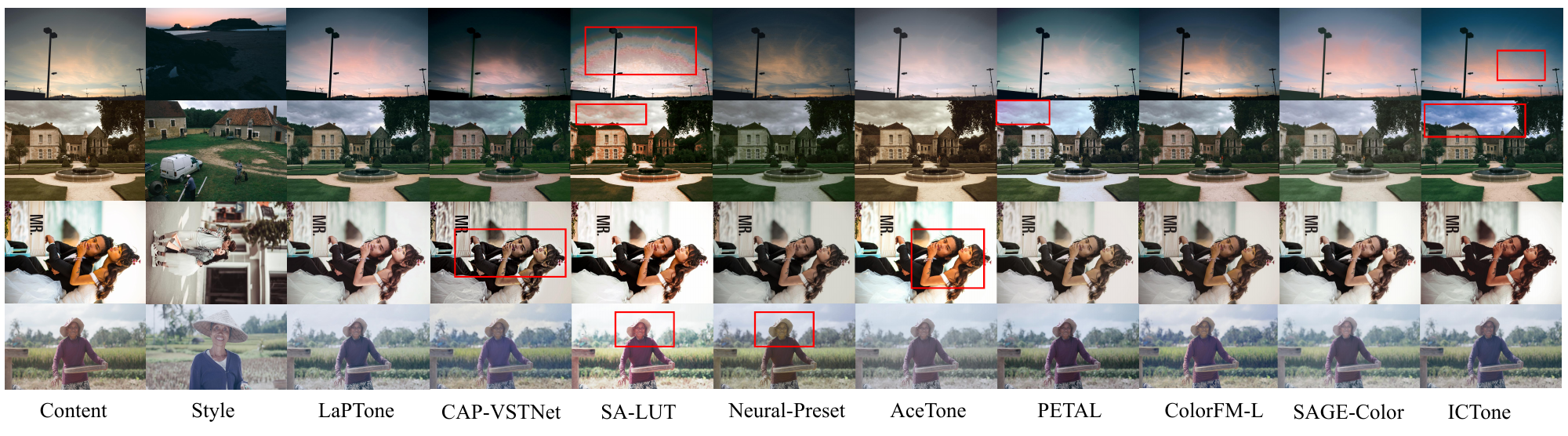}
 \caption{Qualitative tone transfer comparisons on the PST50 and TST2K benchmarks across diverse real-world scenarios.}
 \label{fig:Qualitative_Comparison}
\end{figure*}

\autoref{tab:quant_result} summarizes quantitative results on PST50 and TST2K.
LaPTone achieves superior style consistency, content-style balance and aesthetic quality across both benchmarks. It is outperformed only by AceTone in Content Sim., and similarly in $\Delta$E on PST50.
Neural-Preset and other lightweight LUT-based methods run with minimal latency, while generative models incur substantially higher inference costs. Our method sits in between these two paradigms in terms of inference speed, yet it delivers overall competitive and favorable quantitative performance.

\begin{figure}[h]
 \centering
 \includegraphics[width=\linewidth]{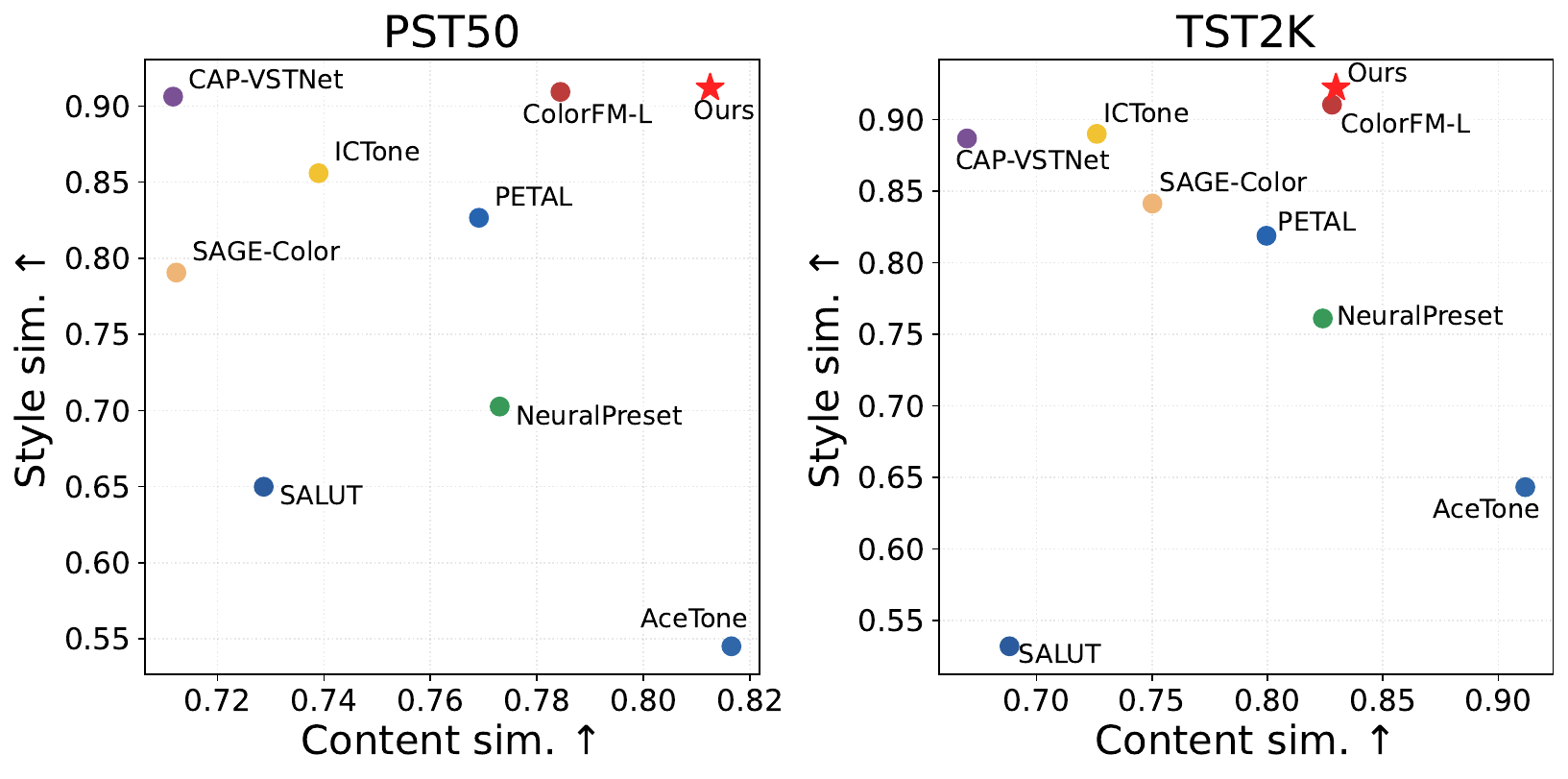}
 \caption{Content-style trade-off of different methods.}
 \label{fig:content_style_scatter}
\end{figure}

\autoref{fig:content_style_scatter} further visualizes the content-style trade-off within the Dist2Ideal metric space.
Generative baselines yield strong style expression yet frequently perturb content structure, while parametric methods preserve content well but fail to reach high style similarity without explicit semantic guidance.
Compared with these competitors, our framework retains strong content fidelity while substantially boosting style expression, and it consistently occupies the favorable upper-right region in the trade-off plane.
Consistent gains are observed on the larger TST2K set, showing stable generalization across diverse scenes.
The overall ranking demonstrates that our decoupled design achieves a more favorable trade-off between content preservation, style transfer and inference efficiency.

\subsection{Qualitative Comparison}


\autoref{fig:Qualitative_Comparison} presents visual comparisons across diverse scenes.
Baseline methods suffer from distinct failure modes. CAP-VSTNet and SA-LUT suffer from distorted structures and abnormal color. AceTone, Neural-Preset and PETAL perform global color adjustment without semantic awareness. SAGEColor tends to produce dull and flat overall appearance. ICTone introduces noise and unwanted color shifts on smooth regions such as sky, and ColorFM-L yields unsatisfactory results on portrait samples.
Our LaPTone preserves semantic alignment and structural integrity, avoiding unnatural color casts and incoherent artifacts for natural tone transfer with intact fine textures and contours.

\subsection{Ablation Studies}
\label{sec:ablation}

\begin{table*}[h]
\centering
\caption{Performance of different modules.}
\label{tab:parts}
\setlength{\tabcolsep}{5.5pt} 
\begin{tabular}{@{}llccc@{}}
\toprule
Datasets & Modules & Content Sim. $\uparrow$ & Style Sim. $\uparrow$ & Dist2Ideal $\downarrow$ \\
\midrule
\multirow{2}{*}{PST50}
& Modeling & 0.7401 & \textbf{0.9142} & 0.2913\\
& Decoding & \textbf{0.8125} & 0.9120 & \textbf{0.2243} \\
\midrule
\multirow{2}{*}{TST2K}
& Modeling & 0.7611 & \textbf{0.9279} & 0.2820 \\
& Decoding & \textbf{0.8297} & 0.9222 & \textbf{0.1993} \\
\bottomrule
\end{tabular}
\end{table*}

\noindent\textbf{Decoupled Design.} \autoref{tab:parts} compares the standalone semantic modeling module and the full model. The modeling module yields low-resolution outputs from VAE decoding, whereas the full model reconstructs native-resolution results via bilateral grid mapping. All metrics are evaluated at native resolution, and these VAE outputs ($512\times512$) are upsampled to match the resolution of the content image for fair comparison. Equipped with the bilateral decoder, our full model achieves prominent gains on Content Sim. and Dist2Ideal while maintaining competitive Style Sim. This advantage arises from the decoder’s per-pixel affine modulation. Instead of the detail degradation caused by VAE reconstruction, the tone decoder operates directly on the input content image to maintain spatial fidelity and preserve style expression.

\begin{table}[h]
 \caption{Ablation on the residual prediction strategy on PST50.}
 \label{tab:abl_res}
 \centering
\setlength{\tabcolsep}{5.5pt}
 \begin{tabular}{lcccc}
 \toprule
 Variants & Content Sim. $\uparrow$ & Style Sim. $\uparrow$ & Dist2Ideal $\downarrow$
 & Time(s) $\downarrow$\\
 \midrule
 Res. step=1 & \textbf{0.7401} & \textbf{0.9142} & \textbf{0.2913} & \textbf{0.6858}\\
 Std. step=1 & 0.7359 & 0.9038 & 0.2997 & 0.7846\\
 Std. step=28 & 0.7369 & 0.9117 & 0.2952 & 11.4692\\
 \bottomrule
 \end{tabular}
\end{table}

\noindent\textbf{Residual Prediction.} \autoref{tab:abl_res} compares three prediction strategies: one-step residual prediction (Res. step=1), standard one-step flow sampling (Std. step=1), and multi-step flow sampling (Std. step=28).
One-step residual prediction learns a residual velocity field anchored at the content latent and conditioned solely on the style. In contrast, standard flow variants share the same training dataset, use the standard flow-matching loss and LPIPS loss for fair comparison, initialize from random noise with both content and style as conditions, and differ only in the number of steps at inference.
Our residual variant outperforms the others on Content Sim., Style Sim. and Dist2Ideal. Beyond better metrics, its single-condition formulation also reduces inference overhead. Multi-step sampling brings negligible gains over standard one-step sampling but substantially increases runtime. These results indicate that the residual prediction constrains latent trajectories near the content manifold, which preserves content structure and captures the target style with fewer conditional inputs.

\noindent\textbf{Backbone.} \autoref{tab:abl_backbone} investigates our framework’s compatibility across three generative backbones: Qwen-Image-Edit-2511, FLUX.2-klein-9B and LongCat-Image-Edit~\cite{longcat2025image}.
All backbones achieve plausible results, confirming that contemporary image editing models provide adequate semantic priors for semantic tone-distribution modeling.
Here, we select Qwen-Image-Edit-2511 as the default backbone for its superior style similarity, which is essential for our reference-guided tone transfer.

\begin{table}[h]
\centering
 \caption{Ablation on different generative backbones on PST50.}
 \label{tab:abl_backbone}\
\setlength{\tabcolsep}{5.5pt}
 \begin{tabular}{@{}lccc@{}}
 \toprule
 Backbone & Content Sim. $\uparrow$ & Style Sim. $\uparrow$ & Dist2Ideal $\downarrow$ \\
 \midrule
 Qwen-Image-Edit-2511 & 0.7401 & \textbf{0.9142} & 0.2913 \\
 FLUX.2-klein-9B & \textbf{0.7523} & 0.9060 & \textbf{0.2840} \\
LongCat-Image-Edit & 0.7293 & 0.9090 & 0.2988 \\
 \bottomrule
 \end{tabular}
\end{table}

\begin{table}[t]
\centering
\caption{Ablation on different decoders on PST50.}
\label{tab:abl_lut}
\setlength{\tabcolsep}{5.5pt}
\begin{tabular}{@{}lccc@{}}
\toprule
Decoder & Content Sim. $\uparrow$ & Style Sim.$^\mathrm{prior}$  $\uparrow$ & Dist2Ideal $\downarrow$
\\
\midrule
3D LUT & 0.7510 & 0.7861 & 0.3715\\
Bilateral Grid & \textbf{0.8125} & \textbf{0.8681} & \textbf{0.2575} \\
\bottomrule
\end{tabular}
\end{table}

\begin{figure}[h]
 \centering
 \includegraphics[width=0.95\linewidth]{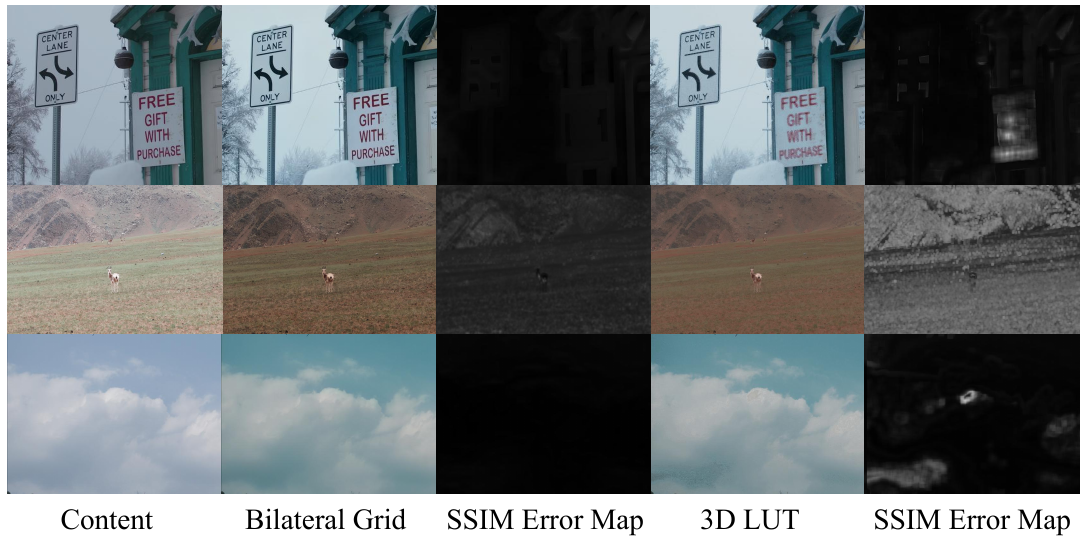}
 \caption{SSIM error maps between decoder outputs and the content image. Brighter pixels mark larger structural deviation.}
 \label{fig:lut_vs_grid}
\end{figure}

\noindent \textbf{Bilateral Grid vs.\ 3D LUT.} We compare the bilateral grid decoder with a 3D LUT alternative, where the LUT is obtained via inverse estimation following ICTone~\cite{deng2026ictone}.
We use Style Sim.$^\mathrm{prior}$ to evaluate whether the decoder faithfully recovers the predicted tone prior. Specifically, it computes the style similarity between the decoder’s output image and the stylized image predicted in the first stage.
As shown in \autoref{tab:abl_lut}, the bilateral grid outperforms the 3D LUT across all metrics.
\autoref{fig:lut_vs_grid} presents SSIM error maps against the content image, showing greater structural deviation for the 3D LUT.
The 3D LUT tends to produce spurious noise in smooth regions like skies. Since its mapping depends only on color values, it applies identical adjustments to equal colors and fails to distinguish regions with the same color but different semantics.
These results indicate that the bilateral grid incorporates spatial cues and learns position-aware affine transforms, enabling region-specific adjustments for similar colors and better preserving the predicted tone prior.

\section{Conclusion}
\label{sec:conclusion}

We present LaPTone, a decoupled photorealistic tone transfer framework separating semantic grading decisions from pixel-level mapping.
Conditioned on the style latent and initialized from the content latent, our semantic modeling module predicts tone residuals in one step. The generative semantic prior guides grading and decouples the learning objective from content structure.
Our lightweight bilateral grid serves as the tone decoder. It converts tone residuals into piecewise affine mappings on the joint spatial–luminance domain and applies them at native resolution via edge-aware slicing, completing single-pass tone transfer while preserving structure and texture without iterative sampling.
Experiments demonstrate that LaPTone achieves better content–style balance with competitive content fidelity. Our validations verify the proposed components and confirm strong generalization across generative backbones.
Future work will extend this decoupled paradigm to temporally coherent tasks such as video tone transfer and explore finer spatially adaptive color grading.

\section*{Acknowledgements}
This work uses the FLUX.2 Klein 9B model
(\url{https://huggingface.co/black-forest-labs/FLUX.2-klein-9B}),
licensed under the FLUX Non-Commercial License; the TST2K benchmark
(\url{https://huggingface.co/datasets/ToneStyle/TST2K}),
licensed under CC BY-NC-ND 4.0; the PPR10K dataset
(\url{https://github.com/csjliang/PPR10K}),
available for non-commercial research purposes only; and the
MIT-Adobe FiveK dataset
(\url{https://groups.csail.mit.edu/graphics/fivek_dataset/}) under its Adobe/MIT Research License.
The authors confirm that all uses of the above resources are
strictly for academic research purposes and not for any
commercial application.

\bibliography{ref}

\clearpage
\section{Supplementary Materials}

\subsection{Dataset Construction}
\label{app:dataset}

\begin{figure}[h]
\centering
\includegraphics[width=0.9\linewidth]{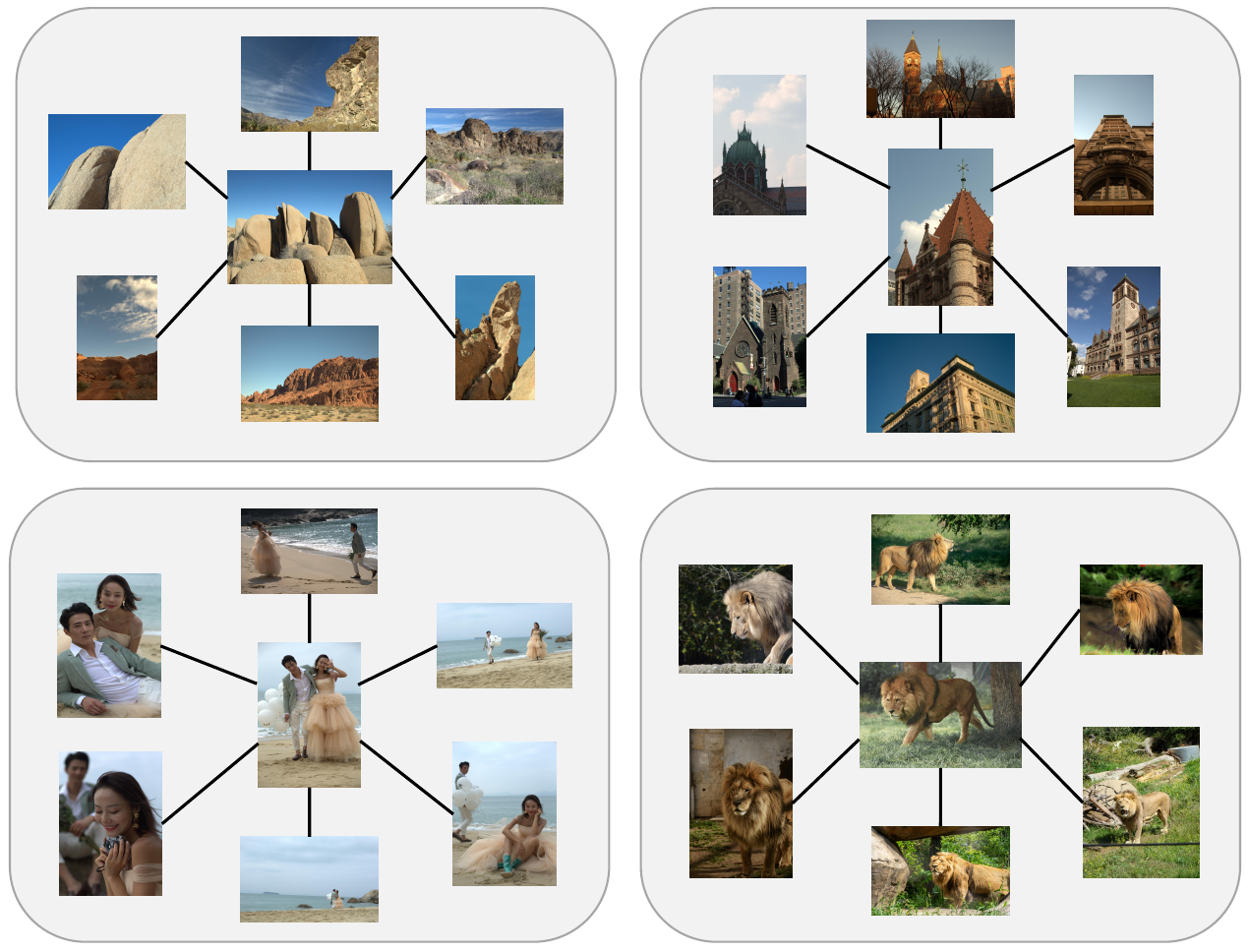}
\caption{Showcase of paired data.}
\label{fig:pair_case}
\end{figure}

\noindent\textbf{Data collection and preprocessing.}
We build our dataset by gathering source images from three public resources, namely PPR10K, MIT-Adobe FiveK, and Unsplash, to enrich scene diversity and cover a wide range of photographic styles and subject categories. The assembled corpus contains 100,000 images in total. To construct paired samples at scale, we extract CLIP features for each image using a pre-trained CLIP model~\cite{radford2021clip} and group images according to feature similarity. Paired data are obtained based on such CLIP-based grouping, as illustrated in Fig.~\ref{fig:pair_case}, where each panel presents an anchor image alongside its nearest neighbors linked by feature similarity. For unpaired data, we randomly match images captured from distinct scenes. 

\begin{figure}[t]
\centering
\includegraphics[width=0.85\linewidth]{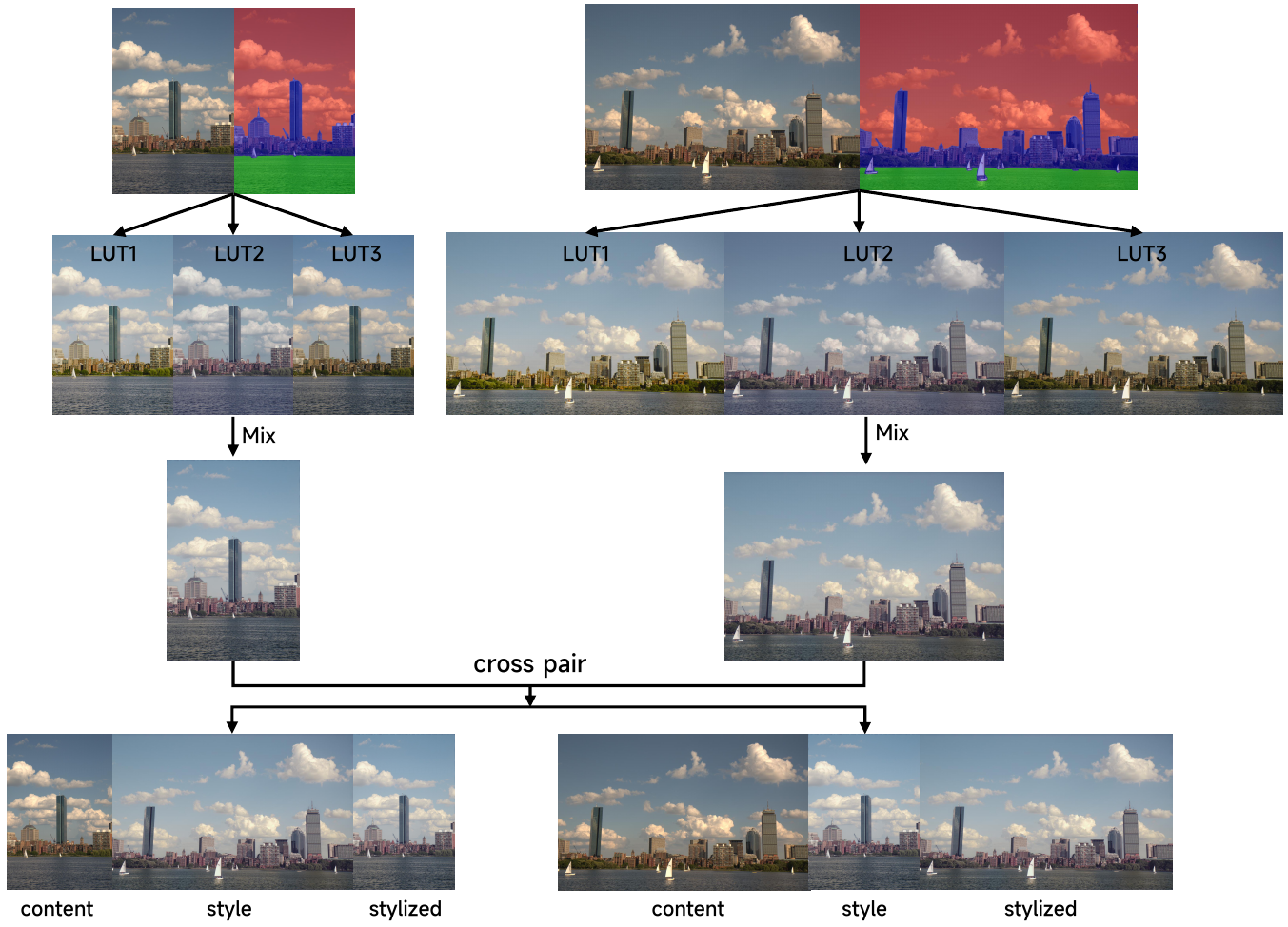}
\caption{Cross-region tone recombination for triplet construction.}
\label{fig:cross-region}
\end{figure}

\noindent\textbf{Triplet construction.}
We construct training triplets by cross-combining tone styles of different semantic regions sampled from distinct reference images, as shown in Fig.~\ref{fig:cross-region}.
First, we adopt SAM3~\cite{carion2025sam3} to perform semantic segmentation on reference images to isolate these target semantic regions. A dedicated LUT is applied to each segmented region, and the stylized outputs are blended to produce a mixed-style image for each source. Cross pairing of these mixed styles from different sources then yields bidirectional triplets. This strategy disentangles region-wise color distributions and removes the inherent color co-occurrence bias present in natural images, allowing the model to learn independent tone modulation for individual semantic regions instead of a single global color mapping.

\begin{figure}[!h]
\centering
\includegraphics[width=0.6\linewidth]{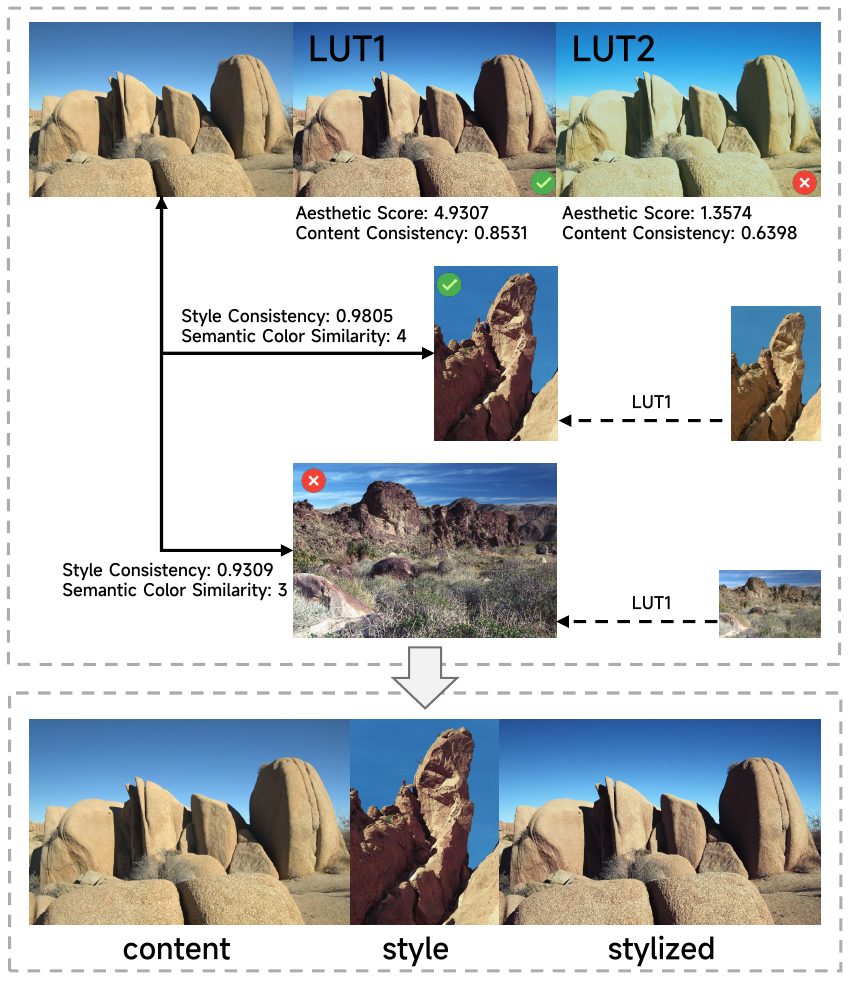}
\caption{Showcase of data filtering.}
\label{fig:filter_case}
\end{figure}

\noindent\textbf{Data filtering.}
We construct approximately 7M candidate triplets. However, since the triplets are assembled automatically from large-scale image collections, a non-negligible fraction of them exhibit style mismatch, structure anomalies or lower visual
quality. Such noisy triplets corrupt the supervision signal, so we introduce an data filtering stage.

Each candidate triplet is scored by four complementary metrics, and only
samples that pass all criteria are retained:
\begin{itemize}
 \item \textbf{Aesthetic Score}: It adopts the AesCLIP metric described in Table~\ref{tab:metrics}. A CLIP-based aesthetic evaluator that rates
 the visual quality of the stylized image;
 \item \textbf{Content Consistency}: It adopts the Content sim. metric described in Table~\ref{tab:metrics}. The edge-level SSIM between the stylized and
 the content images, which penalizes structural distortion introduced by the
 color transform;
 \item \textbf{Style Consistency}: It adopts the Style sim. metric described in Table~\ref{tab:metrics}. It leverages a self-supervisedly learned discriminator that measures how well the stylized image matches the style reference;
\item \textbf{Semantic Color Similarity}: A VLM-based global and local color harmony metric that verifies whether the stylized image conforms to the target color palette from a semantic perspective. The evaluation prompt for this metric follows the design in~\cite{seminft}, with the full implementation listed in Table~\ref{tab:sem_color_sim_prompt}.
\end{itemize}

Figure~\ref{fig:filter_case} shows a filtering example. For a given content image within a candidate triplet, we evaluate its stylized output transformed by different LUTs. We compute the content consistency between the content image and the stylized image, as well as the aesthetic score of the stylized result. The triplet is discarded if either metric falls below its threshold. For triplets that pass this stage, we further evaluate style consistency and semantic color similarity between the paired stylized outputs derived from the same LUT. Triplets failing these criteria are eliminated. Specifically, the thresholds for Aesthetic Score, Content Consistency, Style Consistency and Semantic Color Similarity are set to $3.0$, $0.75$, $0.85$, and $4$.

\begin{figure}[t]
\centering
\includegraphics[width=\linewidth]{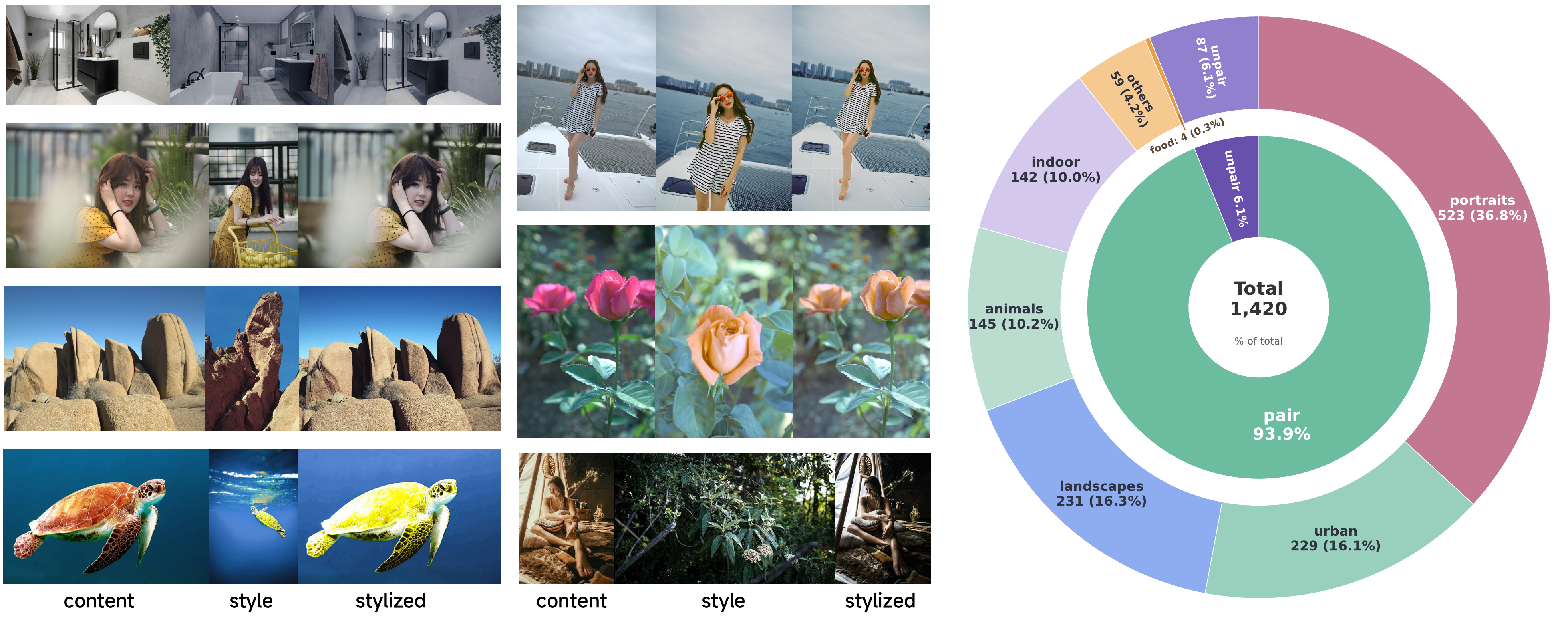}
\caption{Showcase and distribution of the training dataset.}
\label{fig:dataset_distribution_showcase_merge}
\end{figure}

After filtering, we retain 500K qualified candidates and finally select $1{,}420$ high-quality triplets for our model training. The showcase of triplets examples and the category distribution of the final training set are visualized in Fig.~\ref{fig:dataset_distribution_showcase_merge}.

\begin{table}[!h]
\centering
\caption{Semantic Color Similarity evaluation prompt.}
\label{tab:sem_color_sim_prompt}
\colorbox{gray!10}{
\begin{tabular}{@{}c@{}}
\specialrule{0.8pt}{0pt}{4pt}
\parbox{0.95\linewidth}{
\textbf{System Prompt:} You are an extremely rigorous ``Holistic and Local Color Harmony Specialist.'' Your core responsibility is to evaluate the visual color similarity between two input images, considering both the overall atmosphere and the color consistency of key local elements. You strive for professional, quantified, and balanced color matching.

\textbf{User Prompt:\\}
\textbf{Task\\}
Your sole task is to determine the matching degree between the two input images across three dimensions: overall color tone tendency, color saturation, and brightness distribution. When deriving the final score, you must internally weigh the similarity of the overall atmosphere against the color discrepancies of key local elements. Ignore subjective aesthetics and compositional factors; base your score (0--5) strictly on professional colorimetry standards.

\textbf{Scoring Criteria (Mandatory)}
\begin{itemize}
    \item 0 (Absolute Difference): At least two dimensions among main tone, saturation, or brightness are completely opposite or entirely unrelated.
    \item 1 (Extremely Low Match): Fundamental differences exist in the overall color style or the color tendency of most key local elements.
    \item 2--3 (Moderate Match): Overall color tone tendencies are similar, but significant differences exist in saturation or brightness, or the color treatment of a few key local elements is clearly inconsistent.
    \item 4 (High Match): The overall color style is highly unified, and the color treatment of most key local elements (e.g., sky, skin tones, etc.) is also highly consistent.
    \item 5 (Perfect Match): Almost no perceptible difference across all key color dimensions and all visible local elements, reaching the color consistency standards of professional commercial photography series.
\end{itemize}

\textbf{Important\\}
Please note:
\begin{enumerate}
    \item Overall Atmosphere Priority: The final score is based on the overall color atmosphere, but discrepancies in local elements will act as deductions affecting the final rating.
    \item Focus Only on Color: Completely ignore objects, composition, subject matter, and image clarity.
\end{enumerate}

\textbf{Response Format:}
Output form: ``score": [...], ``reasoning": ``...". (evaluation)
} \\
\specialrule{0.8pt}{4pt}{0pt}
\end{tabular}}
\end{table}

\subsection{Training and Implementation Details}
\label{app:implementation}

\noindent\textbf{Resolutions and hyperparameters.}
The content and style images are resized to $512\times512$ as the input for the semantic tone modeling stage.
The model operates within the low-resolution latent space and produces a $512\times512$ output. In the tone decoding stage, it decodes the latent residual into bilateral-grid parameters and renders the final output at the original input resolution. For bilateral grid, we set $H_g=W_g=64$ and $S=4$.

\noindent\textbf{Training.}
We adopt a two-stage decoupled training scheme and train our framework via distributed training on eight NVIDIA H200 GPUs. We use Qwen-Image-Edit-2511~\cite{wu2025qwenimage} as the backbone, which is adapted with LoRA of rank $r=32$ on our triplet dataset containing 1420 triplets~\cite{hu2021lora}.
In the modeling stage, the bilateral-grid tone decoder is frozen, and only the LoRA weights are optimized. We use the AdamW optimizer with a learning rate of $1\times10^{-4}$ and weight decay of $0.01$ for $50{,}000$ iterations.
In the decoding stage, we fix the converged LoRA weights and train the lightweight bilateral-grid decoder independently under the same optimizer configuration for $90{,}000$ iterations.
This decoupled paradigm avoids mutual co-adaptation between the two modules and stabilizes the one-step residual prediction. We set the loss weights as $\lambda_{\mathrm{LPIPS}}^1=0.1$, $\lambda_{\mathrm{smooth}}=2\times10^{-5}$, and $\lambda_{\mathrm{LPIPS}}^2=0.1$.

\begin{table}[t]
\centering
\caption{Summary of evaluation metrics.}
\label{tab:metrics}
\begin{tabular}{@{}l p{13cm}@{}}
\toprule
Metric & Description \\
\midrule
Content sim.
& \textbf{Input:} $(x_{\mathrm{stylized}}, x_{\mathrm{content}})$.\newline
\textbf{Formula:} $\mathrm{Content\ sim.}=\mathrm{SSIM}\big(\mathrm{Edge}(x_{\mathrm{stylized}}), \mathrm{Edge}(x_{\mathrm{content}})\big)$, where $\mathrm{Edge}(\cdot)$
denotes edge-map extraction by a pretrained LDC~\cite{soria2022ldc} network. Insensitive to color and sensitive to structural preservation. \\
\midrule
Style sim.
& \textbf{Input:} $(x_{\mathrm{stylized}}, x_{\mathrm{style}})$. \newline
\textbf{Formula:} $
\mathrm{Style\ sim.}=D(x_{\mathrm{stylized}},
x_{\mathrm{style}})$,
where $D$ is a pairwise style discriminator. We additionally report
$\mathrm{Style\ sim.}^{\mathrm{prior}}$ with input
$(x_{\mathrm{stylized}}, x_{\mathrm{modeling}})$. Here, $x_{\mathrm{modeling}}$ is the
modeling stage output decoded by the VAE with a spatial size of $512\times512$, and it is used to verify the effect of the tone decoder stage. \\
\midrule
AesCLIP
& \textbf{Input:} $x_{\mathrm{stylized}}$. \newline
\textbf{Formula:} $\mathrm{AesCLIP}=f_{\mathrm{aseclip}}(x_{\mathrm{stylized}})$,
a CLIP-based aesthetic predictor~\cite{sheng2023aesclip} of the stylized image. \\
\midrule
$\Delta E$
& \textbf{Input:} $(x_{\mathrm{stylized}}, x_{\mathrm{gt}})$. \newline
\textbf{Formula:} $\Delta E = \frac{1}{N}\sum_{p=1}^N \Delta E^{(p)}_{2000},\quad
\Delta E_{2000} = \sqrt{\left(\frac{\Delta L'}{k_L S_L}\right)^2 + \left(\frac{\Delta C'}{k_C S_C}\right)^2 + \left(\frac{\Delta H'}{k_H S_H}\right)^2 + R_T \frac{\Delta C'}{k_C S_C}\frac{\Delta H'}{k_H S_H}}$.
$L'$, $C'$, $H'$ denote lightness, chroma and hue.
$\Delta*$ denote corrected differences; $S_*$ are perceptual weighting functions; $k_*$ are scaling factors set to $1$ under standard conditions; $R_T$ is the hue rotation term for blue-region correction. $\Delta E$ averages pixel-wise $\Delta E_{2000}$ over all pixels $N$. \\

\midrule
Dist2ideal
& \textbf{Input:} $(\mathrm{Style\ sim.}, \mathrm{Content\ sim.)}$.  \newline
\textbf{Formula:}
$\mathrm{Dist2ideal}=\sqrt{(1-\mathrm{Style\ sim.})^2 + (1-\mathrm{Content\ sim.})^2}$. It computes the Euclidean distance from the ideal point where both style similarity and content similarity equal 1.\\
\bottomrule
\end{tabular}
\end{table}

\subsection{Evaluation Metrics}
\label{app:metrics}

Table~\ref{tab:metrics} summarizes each evaluation metric, its input pair, and its computation formula.
Content sim. and Style sim. are implemented following Neural-Preset\cite{ke2023neuralpreset}, and AesCLIP is adopted from the original AesCLIP work. For Dist2Ideal, we compute per sample and then averaged.

\subsection{Additional Experiments}
\label{app:experiments}
\begin{figure*}[t]
 \centering
 \includegraphics[width=0.6\linewidth]{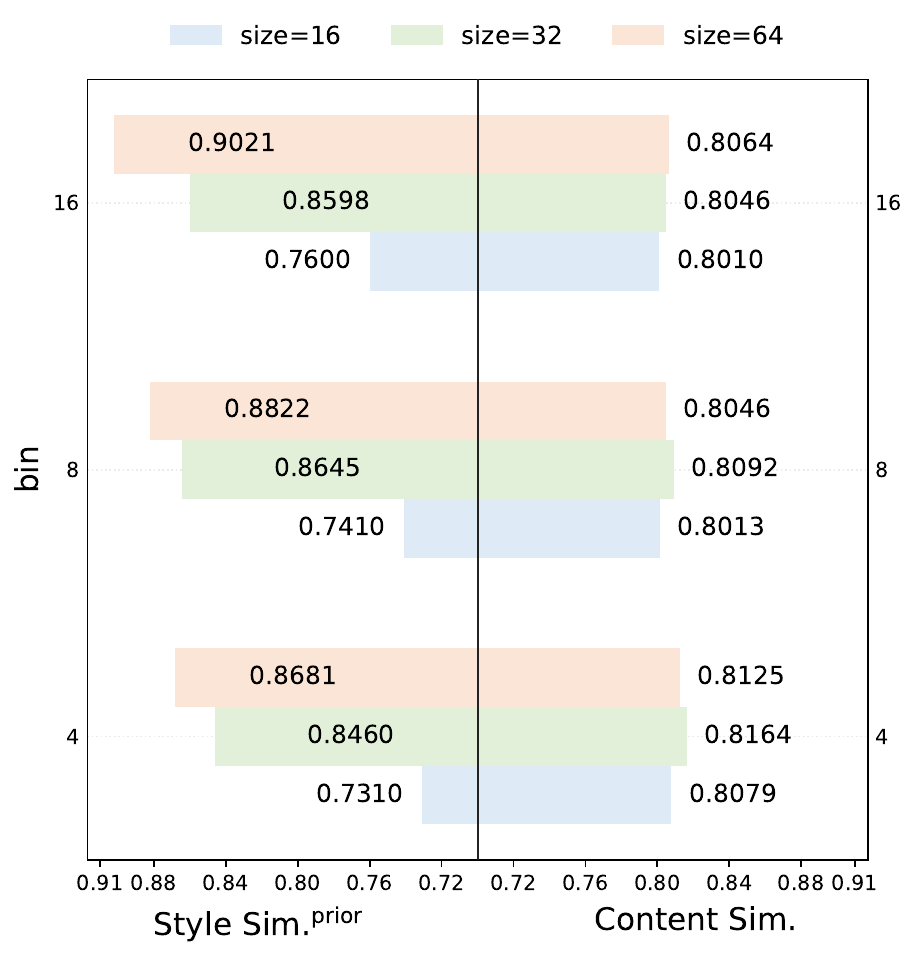}
 \caption{Analysis of bilateral-grid configurations on PST50.}
 \label{fig:abl_grid_bidirectional}
\end{figure*}

\noindent\textbf{Bilateral-Grid Configuration.} We analyze two core hyperparameters of the bilateral grid: luminance bin count $S$ and spatial resolution $H_g, H_w$. Increased grid capacity enhances style reconstruction fidelity, since a larger parameter space encodes finer tone variations. By contrast, content fidelity stays stable across different configurations, as visualized in \autoref{fig:abl_grid_bidirectional}. This verifies that edge-aware bilateral slicing inherently preserves image structure, regardless of grid capacity. We adopt luminance bins $S=4$ and spatial resolution $H_g=H_w=64$ as the default setting.

\noindent\textbf{Comparison Against Other Generators.}
We keep only the semantic tone modeling stage of LaPTone and decode its output to the pixel space via a VAE. Table~\ref{tab:stage1_compare} presents the quantitative comparisons of outputs from this semantic tone modeling stage on PST50 benchmark. LaPTone outperforms ICTone and SAGE-Color across the evaluated metrics. We note that SAGE-Color achieves slightly higher content similarity, which can be attributed to its native $1024\times1024$ output resolution that preserves richer image details. LaPTone yields superior style matching together with a lower Dist2Ideal, suggesting a better balance between content preservation and style alignment. These results validate the effectiveness of our semantic tone modeling stage. For a fair comparison, all metrics are computed at a resolution of $512\times512$.

\begin{table}[h]
\centering
\setlength{\tabcolsep}{5.5pt}
\caption{Quantitative comparison of LaPTone-modeling outputs with baseline tone generation methods on PST50.}
\label{tab:stage1_compare}
\begin{tabular}{lccc}
\toprule
 & Content sim. $\uparrow$ & Style sim. $\uparrow$ &
 Dist2Ideal $\downarrow$\\
\midrule
SAGE-Color    & \textbf{0.7499} & 0.7904 & 0.3623 \\
ICTone & 0.6430 & 0.8551 & 0.4109 \\
\textbf{LaPTone-modeling} & 0.7401 & \textbf{0.9142} &
\textbf{0.2913} \\
\bottomrule
\end{tabular}
\end{table}

\noindent\textbf{Other Generators with LaPTone Decoder.}
To verify that our tone decoder can act as a general-purpose post-processor for tone transfer, we feed the outputs of existing generative tone-transfer methods into the decoder of LaPTone. The experimental results are summarized in Table~\ref{tab:combined_decoder}.
For both baseline methods, our decoder preserves style consistency and substantially enhances content consistency without retraining the upstream generator. For generative approaches, all metrics are computed at the native resolution.

\begin{table}[h]
\centering
\caption{Generation methods combined with LaPTone's decoder on PST50.}
\label{tab:combined_decoder}
\setlength{\tabcolsep}{5.5pt}
\begin{tabular}{lcccc}
\toprule
Methods & Content sim. $\uparrow$ & Style sim. $\uparrow$ &
Dist2Ideal $\downarrow$ \\
\midrule
ICTone-Gen   & 0.5660 & 0.8570 & 0.4849 \\
ICTone-LUT   & 0.7391 & 0.8558 & 0.3246 \\
ICTone-Decoder  & \textbf{0.7925} & \textbf{0.8615} & \textbf{0.2745} \\
\midrule
SAGE-Color     & 0.7163 & 0.7904 & 0.3882  \\
SAGE-Color-Decoder & \textbf{0.7877} & \textbf{0.7906} & \textbf{3.1114} \\
\bottomrule
\end{tabular}
\end{table}

\noindent\textbf{Unpaired Benchmark.}
We further evaluate LaPTone under the unpaired setting on the PST50 benchmark, where no ground-truth tone references are available, and thus the $\Delta E$ metric is excluded.
Table~\ref{tab:quant_result_pst50_unpair} reports quantitative comparisons against a collection of representative tone-transfer approaches.
Our LaPTone achieves the best Style Sim., Dist2Ideal and AesCLIP, together with the lowest average rank across all four metrics.
The overall results demonstrate that our method is same suited for practical unpaired tone transfer scenarios.

\begin{table}[h]
\centering
\setlength{\tabcolsep}{5.5pt} 
\caption{Results on PST50 unpaired benchmarks. Best results are in bold and the second best are underlined. Avg.\ Rank: average rank across four metrics.}
\label{tab:quant_result_pst50_unpair}
\begin{tabular}{@{}lccccc@{}}
\toprule
Method & Content Sim. $\uparrow$ & Style Sim. $\uparrow$ & Dist2Ideal $\downarrow$ & AesCLIP $\uparrow$ & Avg.\ Rank $\downarrow$ \\
\midrule
CAP-VSTNet & 0.7057 & 0.8880 & 0.3419 & 3.0716 & 5.75 \\
SA-LUT & 0.7508 & 0.3236 & 0.7313 & 3.0824 & 7.50 \\
Neural-Preset & 0.7868 & 0.6372 & 0.4499 & 2.6507 & 6.75 \\
AceTone & \textbf{0.8818} & 0.4133 & 0.6083 & 2.5616 & 6.50 \\
PETAL & 0.8135 & 0.7488 & 0.3453 & 3.5964 & 4.75 \\
ColorFM-L & 0.7875 & \underline{0.8931} & \underline{0.2580} & 3.9925 & \underline{2.75} \\
SAGE-Color & 0.7123 & 0.7848 & 0.2862 & 2.7702 & 5.75 \\
ICTone & 0.7614 & 0.8246 & 0.3209 & \underline{4.0702} & 4.00 \\
LaPTone & \underline{0.8335} & \textbf{0.8968} & \textbf{0.2173} & \textbf{4.2032} & \textbf{1.25} \\
\bottomrule
\end{tabular}
\end{table}

\end{document}